\documentclass[a4paper,twoside]{article}

\usepackage{epsfig}
\usepackage{subcaption}
\usepackage{calc}
\usepackage{amssymb}
\usepackage{amstext}
\usepackage{amsmath}
\usepackage{amsthm}
\usepackage{multicol}
\usepackage{pslatex}
\usepackage{apalike}
\usepackage{algorithm2e}
\usepackage[bottom]{footmisc}

\usepackage{xcolor}
\usepackage{booktabs}
\usepackage{makecell}
\usepackage{multirow}
\usepackage{url}
\usepackage{hyperref}
\usepackage{float}

\usepackage{SCITEPRESS}     %

\begin{document}

\title{Anomaly detection using a lite PatchCore for mobile robotic industrial application}

\author{\authorname{LARDON Lelio\sup{1}\orcidAuthor{0009-0006-0923-1464}, GUIS Vincente H.\sup{1}\orcidAuthor{0009-0005-1521-1972} and BUSVELLE Eric \sup{1}\orcidAuthor{0000-0001-5766-5976}}
\affiliation{\sup{1}LIS, UMR 7020 University of Toulon, Aix Marseille Univ., FRANCE}
\email{lelio.lardon@lis-lab.fr ;  vincente.guis@lis-lab.fr ; eric.busvelle@lis-lab.fr}
}


\abstract{This study presents an enhanced anomaly detection approach based on PatchCore, developed in the context of autonomous robotic inspection by Acwa Robotics. The proposed method is designed to run on embedded single board computer, drastically reducing memory usage while maintaining high detection performance. By integrating early stopping  during coreset construction, multi-class unification and dimensionality reduction, our method compresses high-dimensional features and simplifies memory management. Experiments on the MVTec-AD datasets show an over 3\% increase in AUROC instance score alongside a memory bank size reduction exceeding 98\%. The approach also demonstrates robust performances under deteriorated conditions and on the VisA dataset.}

\onecolumn \maketitle \normalsize \setcounter{footnote}{0} \vfill

\section{\uppercase{Introduction}}
\label{sec:Introduction}

The integration of machine learning into embedded systems is a significant challenge, as these systems are often limited by strict hardware and memory constraints. Some models may pose integration issues, particularly in the areas of preventive maintenance and visual Anomaly Detection (AD). At the same time, AD tools are becoming more and more efficient, delivering extremely satisfactory results on public databases. When unconstrained by hardware resources, these models achieve AUROC scores above 99\% ~\cite{GLAD} on popular benchmark.

In this work, we adapt PatchCore ~\cite{Patchcore}, a state-of-the-art anomaly detection method, for embedded systems. We aim to reduce the model's memory footprint while preserving high detection performance. This enables more efficient and deployable anomaly detection solutions for real-world applications with limited computing power and strict energy constraints. In addition to standard benchmark evaluations, we also assess the robustness of our approach under noisy and perturbed conditions.

The objective of anomaly detection is to identify regions or samples that deviate from normal operating conditions. Anomaly detection consists in distinguishing data that deviates from the distribution of normal instances. In our context, an anomaly refers to any visual pattern that significantly departs from the expected appearance of defect-free industrial data.

In order to compare with existing approaches, we evaluate our method using well-established public datasets whose complexity is comparable to that of the targeted industrial application.
\section{\uppercase{Context}}

The work presented here is the result of a project initiated by Acwa Robotics \cite{ACWA}, a company developing autonomous robots for inspecting drinking water pipes. Their system aims to detect leaks and weaknesses such as corrosion. The diversity of defects and unknown structures leads us to the use of Unsupervised Anomaly Detection (UAD). These methods are trained exclusively on defect-free images and identifies anomalies as deviations from the learned distribution of normal data.

Among recent approaches, PatchCore \cite{Patchcore} offers a robust solution for UAD tasks. It extracts patch features from normal images by using intermediate layers of a convolutional neural network (CNN) backbone (a pre-trained classification network). A memory bank is then created to store an arrangement of these features, which represents a large number of samples. At inference, features from test images are extracted in the same manner and compared to the memory bank using a nearest-neighbour search, enabling pixel-level anomaly detection.

According to anomaly detection survey \cite{SurveyIAD}, PatchCore achieves state-of-the-art performance and consistently ranks among top-performing approaches.
It stands out for its high detection accuracy and strong generalization capabilities, making it one of the most reliable (UAD) models available.

\subsection{Plan}
In this work, the related research is first reviewed in Section \ref{sec:Related_work}. The framework is then introduced and the developed modifications are described in Section \ref{Sec:Method_developed}. Subsequently, experiments parameters are presented in Section \ref{sec:Experiments}. Section \ref{sec:Performances} presents the performances on the MVTec-AD and VisA benchmarks. And finally, Section \ref{sec:Conclusion} concludes by summarising the key contributions and proposing directions for future research.

\section{\uppercase{Related Work}} 
\label{sec:Related_work}
Industrial anomaly detection approaches are divided into two categories: reconstruction based techniques and feature-embedding ~\cite{Survey_anomaly_1} \cite{Survey_anomaly_2}.

\paragraph{Reconstruction-based} These methods involve training generative models and require large datasets. The models learn to reconstruct normal image data. For example, autoencoders \textit{UTAD}~\cite{UTAD}, GANs \textit{AnoSeg}~\cite{AnoSeg}, transformers \textit{AnoViT}~\cite{AnoViT} or diffusion models \textit{AnoDDPM}~\cite{AnoDDPM}. During an inference, the reconstruction error between the input and output of the generator is used to indicate the presence of anomalies. 

\paragraph{Feature-embedding} 
These approaches are currently the most widely used. Among the best known methods, the Teacher-Student architecture uses a pre-trained teacher network and a student network trained on normal samples, e.g., \textit{Uninformed Students} ~\cite{Uninformed_Students},  \textit{MKD} ~\cite{MKD}.
One-Class Classification deal with anomaly detection as a one-class problem, forming a hypersphere around the normal data e.g., \textit{PatchSVDD}~\cite{PatchSVDD}, \textit{MemSeg}~\cite{MemSeg}. Distribution Mapping methods work in a similar way but aim to align normal features with a Gaussian distribution e.g., \textit{FastFlow}~\cite{FastFlow}, \textit{PEDENet} ~\cite{PEDENet}, \textit{PaDiM}~\cite{PaDiM}.

\paragraph{More complex model} Some recent works explore multi-view architectures to better capture complex real-world product geometries \cite{multiflows}. While others combine anomaly generation with contrastive learning to improve detection robustness \cite{Distillation}.

\paragraph{Patchcore modifications}Memory Bank methods, such as PatchCore and its variants \cite{CFA}, \cite{DMAD}, store normal image features for fast comparison at inference. While effective, they require substantial memory to store high-dimensional vectors. Recent works have proposed strategies to mitigate this, such as dimensionality reduction and sampling (\textit{DRÆM}~\cite{DRAEM}) or efficient feature aggregation (\textit{EfficientAD}~\cite{EfficientAD}). 
 
Several studies have extended PatchCore itself. For example, self-attention mechanisms \cite{10007829}, few-shot adaptations \cite{2307.10792}, feature alignment pretraining \cite{s24051368}, and segmentation-based or CLIP-based backbones \cite{Kim_Chung_2023}, \cite{GitHub} have been explored. These methods consistently improve detection performance, yet none address the constraints of memory and computation required for deployment on embedded systems, nor combine PatchCore with dimensionality reduction as we propose here. 

\paragraph{Images benchmark} MVTec-AD~\cite{MVTEC} and VisA~\cite{ViSA} are two widely used industrial inspection benchmarks for evaluating the performance of models for detecting anomalies. These datasets contain a wide variety of objects that differ in texture, material and size. This provides realistic conditions in which to assess detection capabilities. Currently, the GLASS~\cite{GLASS} and GLAD~\cite{GLAD} models offer the best performances on these datasets.

\section{\uppercase{Lite PatchCore}}
\label{Sec:Method_developed}

\begin{figure*}[htbp]
\vskip 0.1in
\begin{center}
\centerline{\includegraphics[width=2\columnwidth]{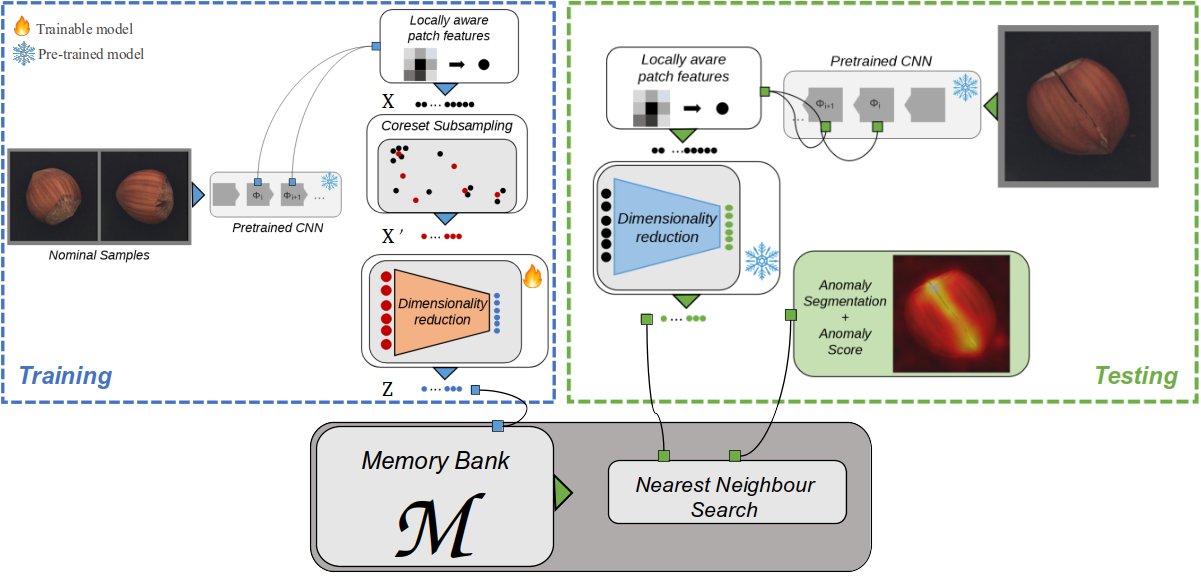}}
\caption{Overview of our modified PatchCore model. Feature extraction and the coreset remain unchanged from the original model. Extracted features $\mathbf{X'}$ from the coreset subsampling are used to fit the dimensional reduction method. Reduced-size features $\mathbf{Z}$ are stored in the memory bank $\mathcal{M}$. During testing, the same method is used to reduce feature size. Anomalies are detected based on the distances between test features and those stored in the memory bank. Scheme design inspired by \textit{Towards Total Recall in Industrial AD} ~\cite{Patchcore}.}
\label{fig:Architecture}
\end{center}
\vskip -0.2in
\end{figure*}

Based on PatchCore, our method modifies the model using three improvements. The first changes the training method, the second selects useful samples, and the third consists of reducing the dimensionality of these stored features. Figure~\ref{fig:Architecture} presents an overview of our final architecture. 

\subsection{First improvement : class unification}
\begin{figure}[htbp]
\begin{center}
\centerline{\includegraphics[width=1.1\columnwidth]{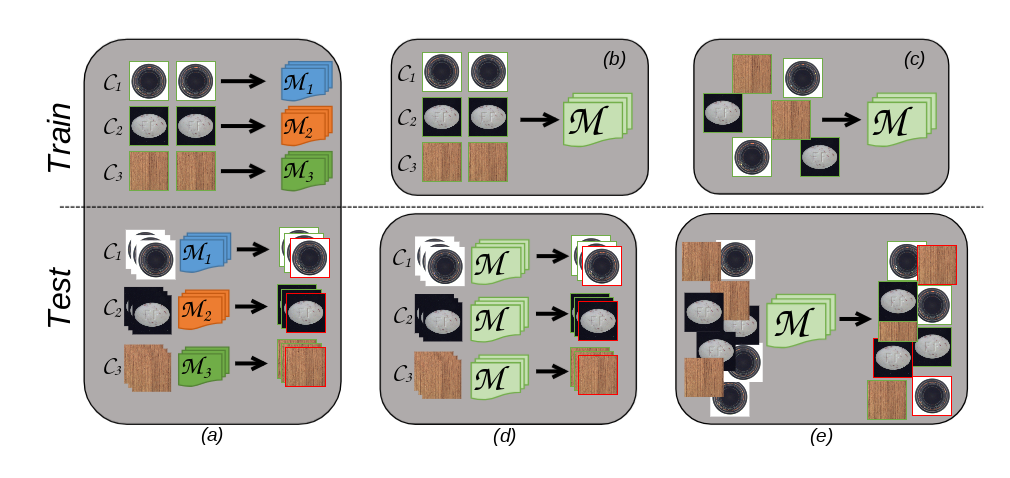}}
\caption{Configuration for UAD unification. Top: training, bottom: testing. (a) \textbf{Default : non-unified} training \& testing. A separate memory bank is created and stored for each class. (b) \textbf{Semi-unified training}: a single memory bank with known class labels.  (c) \textbf{Fully unified training}: a single memory bank without labels. (d) \textbf{Semi-unified testing}: evaluation per class with possible label knowledge (e)  \textbf{Fully unified testing}: all classes evaluated together, anomalies reported without class adjustment. In our study, we use configuration (b) for training and (e) for testing.}
\label{fig:Unifie}
\end{center}
\end{figure}

PatchCore and others UAD methods are often used as non-unified. They build and store a memory bank per class (Fig.~\ref{fig:Unifie}.a). During inference, it is then necessary to know the class of the observed object. Unification removes this constraint by using a single memory bank $\mathcal{M}$, reducing redundancy, memory usage, and simplifying maintenance.

Different unified settings exist depending on the availability of class information. We observed that testing the model on each class independently (Fig.~\ref{fig:Unifie}.d) gives better results than than fully unified testing (Fig.~\ref{fig:Unifie}.e), although both use the same $\mathcal{M}$.

In our context of pipeline environments, classes are not predefined and anomalies are diverse. A unified approach even improves generalization to unseen conditions. Our framework stores all classes in $\mathcal{M}$ and anomalies are identified as features deviating from this memory bank. For the remainder of this work, we focus exclusively on configuration (b)-(e).

\subsection{Second improvement: Coreset with Early Stopping}
The coreset step plays a fundamental role in PatchCore as a data reduction tool. It enables only a representative subset of features to be stored while ensuring optimal representation of the normal patterns. In its original form, the size of this subset is defined by a fixed ratio $l$ of the initial memory bank. For instance, PatchCore-$5\%$ corresponds to a reduction of 20 times of the size of the initial sampling. However, this fixed approach may retain redundant information, leading to unnecessary memory usage without improving detection performance.

To address this limitation, we introduce an early stopping strategy that adaptively determines the appropriate coreset size. Instead of retaining a fixed percentage of descriptors, the process automatically halts once new candidates become too similar to those already stored. In this way, only informative and diverse features are preserved.

\begin{algorithm}[!h]
 \caption{Memory bank creation with early stopping \textcolor{blue}{Blue parts indicate our modifications compared to the original algorithm.}}
 \label{alg:Early_stopping}
 \KwData{Pretrained backbone $\phi$, Patch-feature $\mathcal{P}atch$, hierarchies $j$, nominal data $\mathcal{X}_N$, stride $s$, patchsize $p$, coreset target \textcolor{blue}{max} $l$\textcolor{blue}{$_{max}$}, random linear projection $\psi$, \textcolor{blue}{history distance $h$, derivative threshold $\tau$.}}
 \KwResult{Patch-level memory bank $\mathcal{M}$.}

 $\mathcal{M} \gets \{\}$\;
 \For{$x_i \in \mathcal{X}_N$}{
   $\mathcal{M} \gets \mathcal{M} \cup \mathcal{P}atch_{s,p}(\phi_j(x_i))$\;
 }
 $\mathcal{M}_C \gets \{\}$\;
 \For{$i=0$ \KwTo $l$\textcolor{blue}{$_{max}$}$-1$}{
   $m_i \gets \arg\max\limits_{m \in \mathcal{M} - \mathcal{M}_C} \min\limits_{n \in \mathcal{M}_C} \|\psi(m) - \psi(n)\|_2$\;
   $\mathcal{M}_C \gets \mathcal{M}_C \cup \{m_i\}$\;

   \textcolor{blue}{\If{$i \ge h$}{
     $\text{List\_diff} \gets \{\}$\;
     \For{$j=0$ \KwTo $h-1$}{
       $\text{Difference} \gets |\mathcal{M}_C[i-j] - \mathcal{M}_C[i-j-1]|$\;
       $\text{List\_diff} \gets \text{List\_diff} \cup \{\text{mean}(\text{Difference})\}$\;
     }
     $\text{Avg\_derivative} \gets \frac{\sum \text{List\_diff}}{h}$\;
     \If{$\text{Avg\_derivative} < \tau$}{
       break\;
     }
   }}
 }
 $\mathcal{M} \gets \mathcal{M}_C$\;
\end{algorithm}

Our early stopping method significantly modifies the features selection process. The evolution of the distance between features is analyzed and their derivative is computed. Additional descriptors are considered redundant and no longer relevant for the coreset $\mathcal{C}_s$ when their distances are close to those contained in the memory bank. This method introduces the threshold hyperparameter $\tau$ and the history distance $h$ to identify the breakpoint. Once this threshold is reached for a class, no further descriptors are added to the coreset for that class (see Algorithm~\ref{alg:Early_stopping}).
Hyperparameter $l_{max}$ defines the maximum proportion of features retained if the threshold $\tau$ is not reached. 

This approach reduces computational cost while ensuring the representativity of the coreset. The coreset step is applied independently to each class, ensuring homogeneous representation. This requires the use of the semi-unified training (Fig.~\ref{fig:Unifie}.b). Results are presented in the section \ref{sec:Performances}.

\subsection{Third improvement: Dimensionality reduction}
\label{sec:Dimensionality_reduction}
While offering good performance, PatchCore has the disadvantage of using a large memory bank stored for inference.
This takes the form of a file that can be very voluminous (e.g. 1-2 GBytes for MVTec-AD and VisA). Our approach consists of shrinking the size of this file to save storage space. The features extracted by the backbone have a significant dimensionality, which we want to reduces before storing them. This process reduces the complexity of searching for neighbours and considerably reduces the storage required.

\paragraph{Mathematical formulation}
Let the initial feature set be represented by a matrix $\mathbf{X} \in \mathbb{R}^{a \times n}$, where each row $1,\ldots,a$ corresponds to an observation (a patch), and each column $1,\ldots,n$ represents a feature extracted from the backbone network.

First, a coreset selection function $\mathcal{C}_s$ is applied to $\mathbf{X}$ to reduce the number of observations. This step retains the most relevant observations and produces a reduced feature set $\mathbf{X}' \in \mathbb{R}^{b \times n}$ :
\[
\mathbf{X}' = \mathcal{C}_s(\mathbf{X}),
\]
with $\mathcal{C}_s : \mathbb{R}^{a \times n} \to \mathbb{R}^{b \times n}$ and $b \ll a$.

Next, a dimensionality reduction function $\mathcal{P}$ is applied to $\mathbf{X}'$, projecting the feature space from $n$ dimensions  to $m$ dimensions, with $m \ll n$. The result is a compressed representation $\mathbf{Z} \in \mathbb{R}^{b \times m}$:  
\[
\mathbf{Z} = \mathcal{P}(\mathbf{X}'),
\]
with $\mathcal{P} : \mathbb{R}^{b \times n} \to \mathbb{R}^{b \times m}$.

Finally, the reduced features $\mathbf{Z}=\mathcal{P}\circ\mathcal{C}_s(\mathbf{X})$ are used to construct the memory bank $\mathcal{M}$.  This dimensionality reduction step substantially decreases computational complexity and memory usage.

\paragraph{Dimensionality Reduction functions}
There are many options for reducing the dimensionality of a vector (Table \ref{tab:dim_reduction}). After evaluating various options (such as TSNE, UMAP and  Autoencoder), PCA ~\cite{PCA}(Principal Component Analysis) furnishes the best results,  as the dimensionality reduction method $\mathcal{P}$. PCA offers an ideal compromise between dimensionality reduction and the conservation of useful information for detection (Table \ref{tab:Unified_PCA_result}).

\begin{table*}[htbp]
\centering
\caption{Main dimensionality reduction techniques, with key strengths and limitations.}
\label{tab:dim_reduction}
\renewcommand{\arraystretch}{1.2}
\setlength{\tabcolsep}{4pt}
\begin{tabular}{p{3.5cm} p{4.5cm} p{4.5cm}}
\toprule
\textbf{Method} & \textbf{Strengths} & \textbf{Limitations} \\
\midrule
PCA~\cite{PCA} & Simple, fast; captures linear variance & Fails with non-linear patterns \\
SVD~\cite{SVD} & Effective noise reduction; matrix factorization & Same limits as PCA; linear only \\
NMF~\cite{NMF} & Non-negative factors; interpretable components & Requires additive data; restrictive \\
UMAP~\cite{UMAP} & Preserves global structure; useful for visualization & Less effective for high dimension tasks \\
t-SNE~\cite{TSNE} & Good local clustering in 2D/3D & Poor scalability; not for high dimension use \\
Autoencoders~\cite{AE} & Capture non-linear features; flexible models & Complex training; limited interpretability \\
\bottomrule
\end{tabular}
\end{table*}

\section{\uppercase{Experiments}}
\label{sec:Experiments}

This section outlines the experimental framework used to evaluate the approach. The hardware and software implementation are detailed in section 5.1, followed by the \textit{choice of metric for} evaluation measures in section 5.2. Information retain and early stopping hyperparameter optimization are described in sections 5.3 and 5.4.

\subsection{Implementation Details}
Experiments were run on an NVIDIA A40 GPU (Ampere architecture). This device offers optimized computing capacity for high-demand tasks. Our model is implemented in Python 3.10 and PyTorch 2.1.0. Ultimately, for embedded test, the model %
is intended to be implemented on a single-board computer, like a Nano-Jetson or an equivalent device. The implementation is available at \url{https://gitlab.lis-lab.fr/anomaly/embedded-patchcore}, where we provide the full source code and details for reproducibility on MVTec-AD.

To evaluate the proposed modifications to PatchCore, we initially retrieved the source code from the official GitHub repository \cite{GitHub}. From this base, we integrated several additional modules to evaluate the impact of various configurations and adjustments. Memory bank $\mathcal{M}$ takes the form of a Faiss (Facebook AI Similarity Search) file \cite{Faiss}, optimizing the memory-speed-precision tradeoff. The parameters were set according to the repository's recommendations, including approximate greedy coreset selection with $l=10$\% and utilization of layers 2 and 3 of the WideResNet50 backbone model\cite{WideResNet}, generating feature vectors of 1024 dimensions. Layer 2 generates \(28 \times 28\) $= 784$ vectors, each with 512 features, while layer 3 produces \(14 \times 14\) vectors, with features size of 1024. Features extracted from these layers are aggregated in order to integrate patch information from two different levels. Indeed layer 2 offers fine-grained information, while layer 3 offers higher-level information. Input image are resized to \(224 \times 224\) pixels and subdivided into \(28 \times 28\) patches in the backbone. This architecture produces feature vectors $\mathbf{X} \in \mathbb{R}^{a \times 1024}$, with \(a = 784  \times\) number of training images.

The MVTec-AD dataset contains around 3,600 training images (without anomalies) and generates 2.8 million features of 1024 dimensions before the coreset selection ($\mathbf{X} \in \mathbb{R}^{2.8 \times 10^6 \times 1024}$). $\mathbf{X}$ is L2-normalized to reduce irrelevant variations.
\subsection{Metrics}
The metrics chosen for this work are: AUROC (Area Under the Receiver Operating Characteristic curve) \cite{AUROC}, Max F1-score and Faiss file size.
AUROC measures the ability to identify normal from abnormal data. Full-pixel AUROC evaluates how well the method localize anomalies at the pixel level, while instance-level AUROC estimates its ability to classify entire image. Higher AUROC values indicate better performance, with 1.0 indicating perfect discrimination and 0.5 indicating random guessing. The F1-score is used to assess the model's ability to accurately identify anomalies while minimizing false positives and false negatives. Higher values indicate better performance. Max F1-score corresponds to the maximum value of the F1-score obtained by setting optimal threshold. The size of the Faiss file is also used to evaluate the model's performance. This file corresponds to the memory bank stored. The smaller it is, the easier it will be to store it into a constrained embedded system.

\subsection{Information retain}
Dimensionality reduction function $\mathcal{P}_{PCA}$ was applied after the coreset step to avoid compressing data not retained. The percentage of information retained is calculated using the eigenvalues of each principal component. 

\begin{equation*}
\text{Information retained (\%)} = \frac{\sum_{i=1}^{k} \lambda_i}{\sum_{i=1}^{n} \lambda_i} \times 100%
\end{equation*}
where $\lambda_i$ is the $i$-th eigenvalue for the covariance,
$k$ is the number of retained principal components $(1 \leq k < n)$, $n$ is the number of original features.

\subsection{Early Stopping hyperparameters}
\label{Sec:ES_param}
Parametric research bellow has optimized the values of history distance $h$, threshold $\tau$ and coreset target $l_{max}$. By fine-tuning these parameters, a more effective and relevant selection of features can be achieved. An analysis of the dataset shows significant disparities among classes, with certain classes being over-represented while others are under-represented. For instance, a class such as toothbrush requires retaining more than 10\% of its features to ensure adequate representation, while the capsule class needs less than 5\%. Additionally, the parameter $l_{max}$ defines the maximum number of projection features to retain, serving as a limiting factor only for classes that fail to reach stabilization.
\textit{$\tau$=2e-6}, \textit{$h$=20} and \textit{$l_{max}$=50\%} appear to be appropriate parameters for the MVTec-AD dataset (Table ~\ref{tab:Table_coreset_reduc_result}).

\paragraph{Parametric research}

The early stopping parameters are selected by analyzing the evolution of distances during coreset construction. Plateaus in these curves indicate when additional features bring little added value; this is the point where early stopping should be triggered. A small stability threshold $\tau$ combined with a sufficient history window $h$ ensures that stopping decisions rely on consistent trends rather than local fluctuations.

\begin{table}[htbp]
\centering
\caption{Evaluation of early stopping with and without PCA (32D) on MVTec-AD dataset. Parameters are history distance $h$ (top row) and threshold $\tau$ (bottom row). \textcolor{red}{Red} values indicate the best performance per metric.}
\label{tab:earlystop_pca}
\setlength{\tabcolsep}{4pt}
\renewcommand{\arraystretch}{1.2}
\begin{tabular}{lccccc}
\toprule
& Parameters  & Default & \multicolumn{3}{c}{With PCA (32D)} \\
& $h$ & -- & {10} & {10} & {5} \\
& $\tau$ & -- & {1e-6} & {3e-6} & {3e-6} \\
\midrule
\multicolumn{2}{l}{Instance AUROC}  & 0.928 & \textcolor{red}{0.929} & 0.913 & 0.902 \\
\multicolumn{2}{l}{Full Pixel AUROC}      & \textcolor{red}{0.972} & \textcolor{red}{0.972} & 0.966 & 0.964 \\
\multicolumn{2}{l}{Max F1-score}          & 0.627  & \textcolor{red}{0.628} & 0.625 & 0.626 \\
\multicolumn{2}{l}{File Size (MB)}        & 36.42 & 33.1 & 10.0 & 7 \\
\bottomrule
\end{tabular}
\end{table}

\begin{figure}[htbp]
\centering
\centerline{\includegraphics[width=\columnwidth]{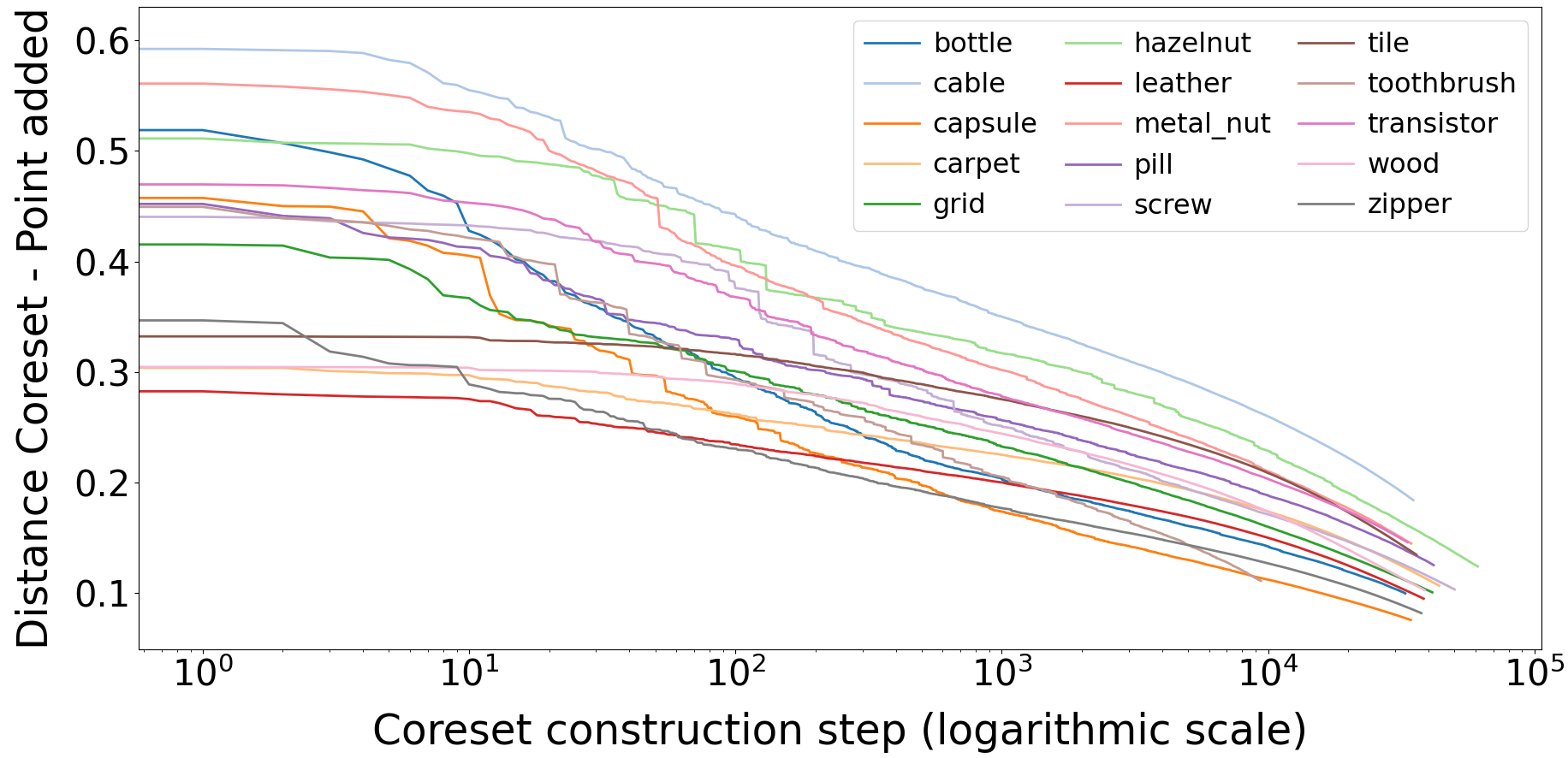}}
\caption{Evolution of distances during the construction of the
coreset for a $l$ = 20\% in standard PatchCore. Class from MVTec-AD.}\label{fig:stabilization_curve}
\end{figure}

Table~\ref{tab:earlystop_pca} and ~\ref{tab:Table_coreset_reduc_result} report results for different parameter settings with and without PCA (32D). Several configurations substantially reduce memory usage while preserving high AUROC at both instance and pixel level. Figure~\ref{fig:stabilization_curve} illustrates stabilization behavior for one class, showing how multiple iterations may be required before distances converge. For instance, the leather class requires fewer features than the cable class.

It should be noted that the optimal values of $\tau$ and $h$ may vary across datasets due to differences in data distribution. We therefore recommend testing several parameter combinations and visually inspecting stabilization curves to select a configuration that balances compactness and performance.

\section{\uppercase{Performances}}
\label{sec:Performances}

\subsection{Results}
\begin{table*}[t]
\centering
\caption{Impact of PCA on evaluation metrics for MVTec-AD and VisA datasets with fully unified configuration.  \textcolor{blue}{Blue} indicate where the best score obtained is from PCA, while values in \textcolor{red}{red} indicate when the best score is obtained with the default setting (without reduction).}
\label{tab:Unified_PCA_result}
\renewcommand{\arraystretch}{1.1}
\fontsize{9}{11}\selectfont
\begin{tabular}{l|cccccc|c}
\toprule
Method & \multicolumn{6}{c}{\textit{Our model (PCA)}} & \textit{PatchCore (No reduction)} \\
Features Length & 16 & 32 & 64 & 128 & 256 & 512 & 1024 \\
\midrule
\multicolumn{8}{c}{\textbf{Unified MVTec-AD Dataset}} \\
\midrule
Instance AUROC         & \textcolor{blue}{0.930} & \textcolor{blue}{0.928} & \textcolor{blue}{0.917} & \textcolor{blue}{0.907} & 0.899 & 0.890 & 0.899 \\
Full Pixel AUROC       & \textcolor{blue}{0.969} & \textcolor{blue}{0.972} & \textcolor{blue}{0.970} & \textcolor{blue}{0.969} & \textcolor{blue}{0.968} & \textcolor{blue}{0.968} & 0.965 \\
Max F1-Score           & 0.596 & \textcolor{blue}{0.627} & \textcolor{blue}{0.630} & \textcolor{blue}{0.628} & 0.621 & 0.615 & 0.622 \\
\makecell[l]{Information\\Retained (\%)} & 42.68 & 55.77 & 68.63 & 79.65 & 88.70 & 95.67 & 100.00 \\
\makecell[l]{Memory Bank\\Weight (MB)}   & \textcolor{blue}{18.21} & \textcolor{blue}{36.42} & \textcolor{blue}{72.83} & \textcolor{blue}{145.67} & \textcolor{blue}{291.34} & \textcolor{blue}{582.67} & 1165.35 \\
\midrule
\multicolumn{8}{c}{\textbf{Unified VisA Dataset}} \\
\midrule
Instance AUROC         & 0.915 & 0.925 & 0.927 & 0.925 & 0.920 & 0.915 & \textcolor{red}{0.933} \\
Full Pixel AUROC       & 0.945 & 0.947 & 0.947 & 0.944 & 0.943 & 0.945 & \textcolor{red}{0.957} \\
Max F1-Score           & \textcolor{blue}{0.414} & 0.407 & 0.407 & 0.405 & 0.402 & 0.402 & 0.411 \\
\makecell[l]{Information\\Retained (\%)} & 43.49 & 57.06 & 69.46 & 80.22 & 88.99 & 95.77 & 100.00 \\
\makecell[l]{Memory Bank\\Weight (MB)}   & \textcolor{blue}{38.60} & \textcolor{blue}{77.20} & \textcolor{blue}{154.50} & \textcolor{blue}{309.10} & \textcolor{blue}{618.10} & \textcolor{blue}{1236.17} & 2472.40 \\
\bottomrule
\end{tabular}
\end{table*}

The results obtained  with MVTec-AD are based on an average calculated over 30 training repetitions, with random shuffle. The standard deviation between the results of the different training sessions leads us to confidence intervals whose size is of the order of a thousandth. Randomness has little impact on the method or on the memory bank $\mathcal{M}$.

The first part of Table \ref{tab:Unified_PCA_result} shows the results obtained with the MVTec-AD unified database. These results demonstrate that applying $\mathcal{P}_{PCA}$ to the latent space of the PatchCore memory bank $\mathcal{M}$ furnishes a  double improvement over the classical Patchcore method. As expected, the size of the memory bank is considerably reduced, but also, the detection capacity of the model increases.  
Special attention was given to the size 32, which turned to be particularly effective with MVTec-AD dataset. A PCA that reduces the features from 1024 to this size offers an ideal solution. The memory bank $\mathcal{M}$ is reduced from 1165.35 MB to 36.42 MB, a reduction of over 96\%. The size of the file required to perform the PCA projection is negligible compared with the size of $\mathcal{M}$ (less than 1 MB). In addition, anomaly detection performance is also improved. AUROC metrics show significant increases, both for instance detection and pixel location. The Max F1-score also increases, highlighting the efficiency of the method for AD.

\begin{figure}[htbp]
\vskip 0.2in
\begin{center}
\centerline{\includegraphics[width=\columnwidth]{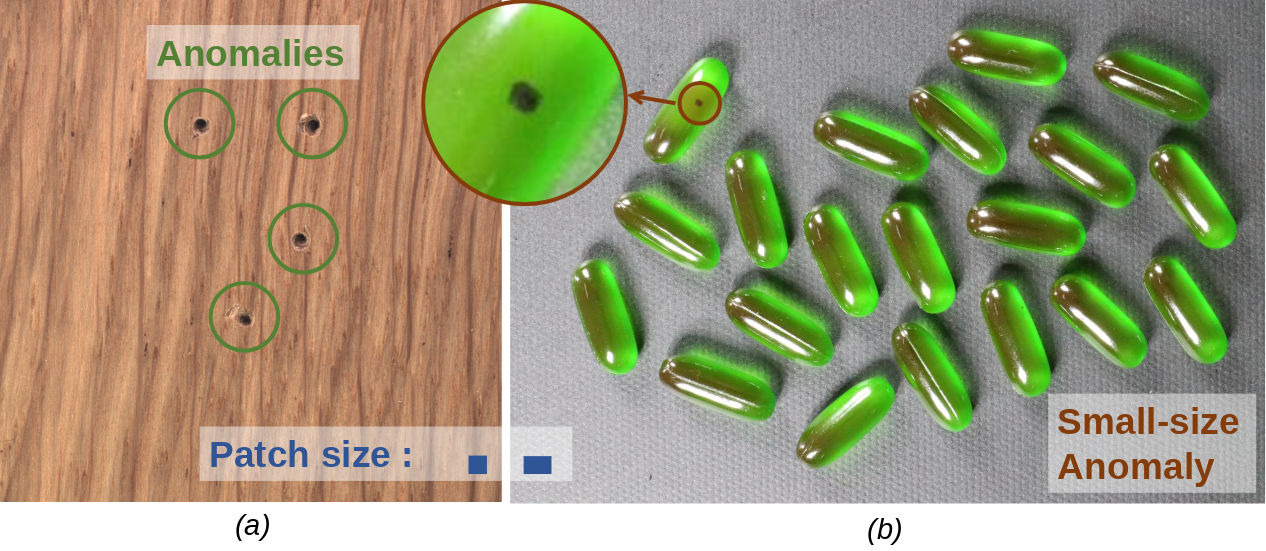}}
\caption{Anomaly size comparison. (a) Image from MVTec-AD (b) Image from VisA dataset. Smaller anomalies are more difficult to detect. The blue rectangles represent the size of the 28x28 patches once the images have been reduced}
\label{fig:Patch_size}
\end{center}
\vskip -0.2in
\end{figure}

\paragraph{VisA} The results obtained with VisA  are a bit less effective than those with MVTec-AD. The AUROC and F1-score metrics are slightly reduced (less than 1\%) with the addition of PCA compared to without it. The optimal number of dimensions for VisA dataset seem to be 64. MVTec-AD and VisA datasets differ in the nature of the images they contain. Some classes in the VisA dataset present very small anomalies, such as those found in capsules. The visualization of patch sizes (Figure ~\ref{fig:Patch_size}) reveals that certain anomalies are significantly smaller, which may limit the amount of information that can be gathered about them. $\mathcal{P}_{PCA}$ simplifies the latent space of our model, resulting in a loss of feature complexity, which can contribute to this performance degradation. However, the performance reduction remains acceptable, given the substantial reduction in the memory size required to store the memory bank.

\begin{table*}[t]
\centering
\caption{Impact of the Early Stopping method on the performance of the MVTec-AD dataset, with a fully unified configuration. Values highlighted in \textcolor{blue}{blue} indicate the best score obtained with Early Stopping, while values in \textcolor{red}{red} indicate the best score obtained with the default setting. The values of $h$ and $\tau$ are discussed in section~\ref{Sec:ES_param}. The percentage retained indicates the proportion of features kept by the coreset with parameters $h$ and $\tau$.}
\label{tab:Table_coreset_reduc_result}
\renewcommand{\arraystretch}{1.2}
\fontsize{9}{11}\selectfont
\setlength{\tabcolsep}{8pt}
\begin{tabular}{lccc|ccc}
\toprule
 & \multicolumn{3}{c|}{PatchCore} & \multicolumn{3}{c}{Ours$_{\text{PCA32}}$} \\
\cmidrule(lr){2-7}
 & Default & \multicolumn{2}{c|}{Early Stop} & Default & \multicolumn{2}{c}{Early Stop} \\
\midrule
History distance $h$  & - & 20 & 5 & - & 20 & 5 \\
Threshold $\tau$      & - & 2e-6 & 2e-6 & - & 2e-6 & 2e-6 \\
Percentage retained   & 10\% & 6.54\%  & 3.81\%  & 10\% & 6.54\% & 3.81\% \\
\midrule
Instance AUROC        & 0.899 & \textcolor{blue}{0.909} & 0.905 & 0.928 & \textcolor{blue}{0.931} & 0.923 \\
Full pixel AUROC      & 0.965 & \textcolor{blue}{0.968} & 0.966 & \textcolor{blue}{0.972} & 0.971 & 0.969 \\
Max F1-score          & 0.622 & \textcolor{blue}{0.626} & 0.622 & 0.627 & \textcolor{blue}{0.628} & 0.627 \\
Memory weight (MB)    & \textcolor{red}{1165.35} & 820.0 & \textcolor{blue}{502.2} & 36.42 & 25.6 & \textcolor{blue}{15.7} \\
\bottomrule
\end{tabular}
\end{table*}
\paragraph{Early Stopping}
Table~\ref{tab:Table_coreset_reduc_result} illustrates results with Early Stopping improvement. Thanks to this method, the memory bank can be reduced once again, from 96\% to 98\%. The selected hyperparameters allow to maintain high performance and can even improve detection, according to AUROC and F1-score metrics.

\subsection{Noise Tolerance}
For industrial application, it is crucial to ensure that the method performs well in the presence of noise. To test their robustness three types of noise are considered: Gaussian blur, Salt \& Pepper noise and Gaussian Noise. The figure \ref{fig:Illustration_bruit} below illustrates the impact on the images of the different noises tested. Training images are noise-free, unlike the test ones, also these tests do not include our early stopping method.

\begin{figure}[htbp]
\centering
\includegraphics[scale=0.25]{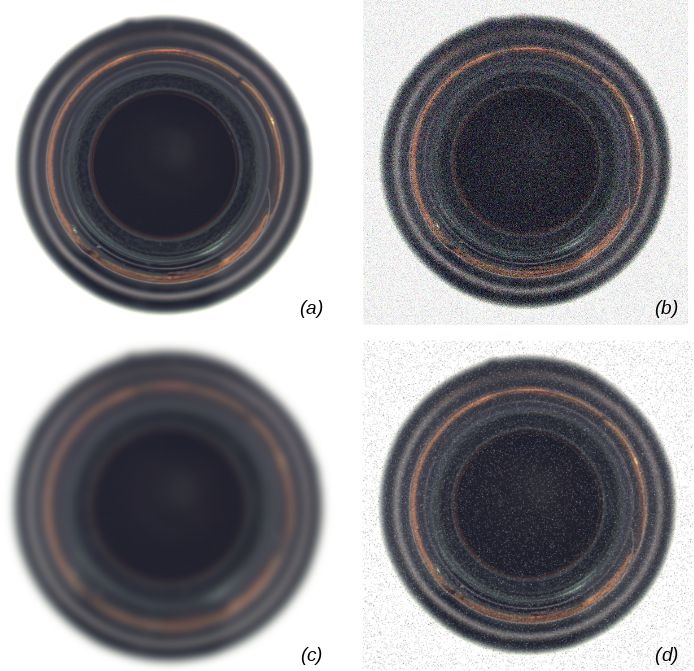}
\caption{Illustration of noise on test images on bottle (mvtec). (a): Original image (b): Gaussian Noise $\sigma =35$ with $SNR=10.8$ dB (c): Gaussian Blur, $Radius=10$ with $SNR=19.88$ dB (d): Salt \& Pepper 5\% with $SNR=10.87$ dB }\label{fig:Illustration_bruit}
\end{figure}

\begin{figure*}[t]
\begin{center}
\centerline{\includegraphics[width=1\textwidth]{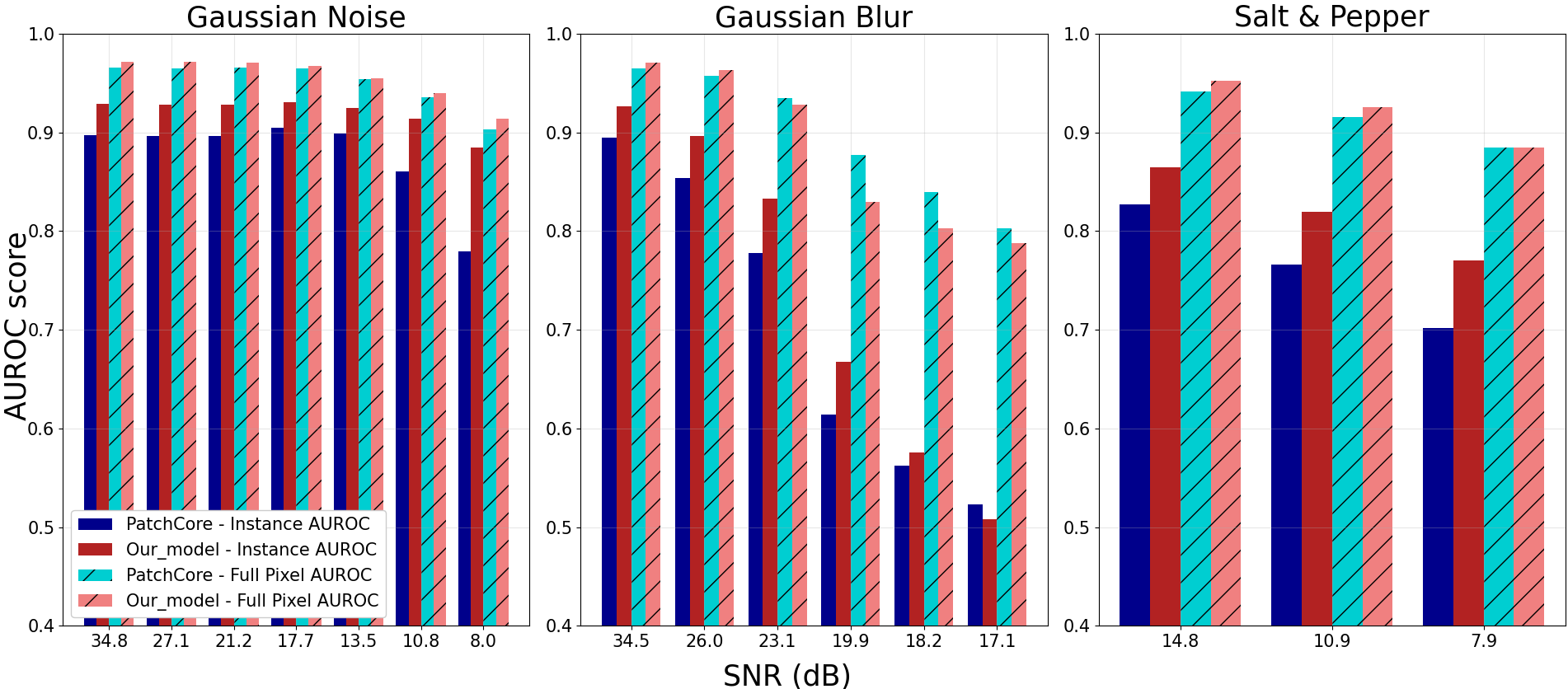}}
\caption{Comparison of the AUROC performances obtained by our model and the reference PatchCore for different noise on MVTec-AD with fully unified configuration. The closer the AUROC score is to 1, the better the detection. \textit{Gaussian Noise $\sigma$: 2, 5, 10, 15, 25, 35, 50. Gaussian blur radius: 1, 5, 10, 15, 20. Salt and Pepper corrupted pixels : 2\%, 5\%, 10\%.}}
\label{fig:Noises_results}
\end{center}
\end{figure*}

Figure~\ref{fig:Noises_results} shows the results obtained in terms of AUROC when noise is added to the input images. These results were obtained by testing our images with two model configurations. The first one corresponds to the default PatchCore configuration, while the second incorporates a PCA-32 dimensional reduction. These results highlight that the dimensional reduction gives better results than the classical PatchCore even in the presence of noise. Most of the time, our model outperforms the default PatchCore model.

\subsection{Discussion}
With $\mathcal{P}_{PCA}$, our model enhances the performances of PatchCore by compressing the data into a lower-dimensional space, retaining the most relevant and discriminative features. Reducing the size of the memory bank by more than 96\% retains more than 50\% of the information (Table \ref{tab:Unified_PCA_result}). In fact, we observed that high-dimensional features often contain redundant or noisy information. The optimal number of dimensions may vary depending on the data. In our experiments, reducing the dimensionality to 32 for MVTec-AD and 64 for VisA, effectively capture the necessary information, while also reducing the memory size. Additionally, the PCA helps mitigate the Curse of Dimensionality \cite{Curse_dimensionnality} by making distances between data points more meaningful and reducing sparsity.

\subsection{Embedded system integration}

\begin{table}[htbp]
\centering
\caption{FPS obtained for different configurations. On the Jetson Nano device, the PatchCore model could not be executed due to insufficient memory to store the memory bank. Uncertainties are Type A.}
\label{tab:fps}
\begin{tabular}{lcccc}
Device &
\textit{PCA32} &
\textit{PatchCore} \\
\midrule
Jetson    & 0.183 $\pm$ 0.004 & -- \\
Computer  & 25.7 $\pm$ 0.5  & 22.2 $\pm$ 0.2 \\
\bottomrule
\end{tabular}
\end{table}

To validate the deployability of our approach, we implemented the model on an Nvidia Jetson Nano computer board (4 GB RAM) as reported in Table~\ref{tab:fps}. In our application context, only a few frames per second are required to ensure reliable robot operation, so the addition of an extra inference step does not pose a limitation. Further efficiency gains could nevertheless be achieved through low-level optimizations, such as porting the current Python implementation to C (in general, the speed is multiplied by ten).

\section{\uppercase{Conclusion and Future Work}}
\label{sec:Conclusion}
\subsection{Conclusion}
This study presents improvements to the PatchCore anomaly. Three strategies were introduced. Dimensionality reduction with PCA to compress high-dimensional features, multi-class unification and an early stopping mechanism for coreset construction. These techniques enable robust anomaly detection under strict memory, noisy environments and computational constraints.

Experiments on MVTec-AD and VisA show that our approach reduces memory consumption by more than 96\% up to 98\% when combining PCA-32 with early stopping. The ideal component size for PCA varies with dataset complexity. On the VisA dataset, superior results were achieved by retaining 69.5\% of the information using PCA-64, whereas on MVTec-AD, retaining 55.8\% of the information with PCA-32 was sufficient. The proposed method maintains competitive, and sometimes superior, detection performance compared to the original PatchCore. Additional robustness tests under noisy and perturbed conditions confirm its relevance for real-world deployments, particularly in the context of water pipeline inspection. 

By bridging the gap between state-of-the-art performance and resource-limited environments, our model stands out as a promising and practical solution for embedded anomaly detection. Acwa Robotics' robot could use this technology to improve its inspection campaigns, resulting in better pipeline maintenance and more accurate detection of anomalies.

\subsection{Future Work} 

The next step is to validate our method using images of pipeline from Acwa Robotics.

An upstream module could calculate the complexity of the dataset and recommend the optimal hyperparameters. Currently, the size of the dimensionality reduction and early stopping parameters are chosen empirically. 

\section*{\uppercase{Acknowledgements}}

The authors would like to thank Acwa Robotics for leading the \textit{SONAR-$ H_2O$} pipe inspection project, as well as \textit{ALTEREO} for their collaboration. Funds were provided by the FRANCE 2030 investment plan, Région Sud and by Bpifrance. We are also grateful to Professor Thirion-Moreau for lending the Jetson Nano onboard computing module used in this work. 
This work builds upon the open-source project PatchCore, released under the Apache 2.0 License. We gratefully acknowledge the authors for their contribution to the scientific community.

\paragraph{AI assisted copy editing} During the preparation of this work the authors used \textit{Le Chat} developed by MistralAI, \textit{Perplexity} by Perplexity AI and \textit{ChatGPT} developed by OpenAI in order to help with the English translation, improve readability and language of the manuscript. After using these tools, the authors reviewed and edited the content as needed and take full responsibility for the content of the published article.

\bibliographystyle{apalike}
{\small
\bibliography{example}}

\begin{thebibliography}{}

\bibitem[ACWA Robotics, 2022]{ACWA}
ACWA Robotics (2022).
\newblock Acwa robotics website.
\newblock \url{https://www.acwa-robotics.com/}.

\bibitem[Awan, 2023]{TSNE}
Awan, A.~A. (2023).
\newblock Introduction to t-sne.
\newblock \url{https://www.datacamp.com/tutorial/introduction-t-sne }.

\bibitem[Baruah, 2023]{SVD}
Baruah, I.~D. (2023).
\newblock Dimensionality reduction techniques — pca, lca and svd.
\newblock
  \href{https://medium.com/nerd-for-tech/dimensionality-reduction-techniques-pca-lca-and-svd-f2a56b097f7c}{link}.

\bibitem[Batzner et~al., 2024]{EfficientAD}
Batzner, K., Heckler, L., and König, R. (2024).
\newblock Efficientad: Accurate visual anomaly detection at millisecond-level
  latencies.

\bibitem[Bergmann et~al., 2019a]{MVTEC}
Bergmann, P., Fauser, M., Sattlegger, D., and Steger, C. (2019a).
\newblock Mvtec ad — a comprehensive real-world dataset for unsupervised
  anomaly detection.
\newblock In {\em 2019 IEEE/CVF Conference on Computer Vision and Pattern
  Recognition (CVPR)}, pages 9584--9592.

\bibitem[Bergmann et~al., 2019b]{Uninformed_Students}
Bergmann, P., Fauser, M., Sattlegger, D., and Steger, C. (2019b).
\newblock Uninformed students: Student-teacher anomaly detection with
  discriminative latent embeddings.
\newblock {\em CoRR}, abs/1911.02357.

\bibitem[Carluccio et~al., 2023]{GitHub}
Carluccio, A., Luigi, F., and Longo, S. (2023).
\newblock {G}it{H}ub -
  {L}uigi{F}ederico/{P}atch{C}ore-for-{I}ndustrial-{A}nomaly-{D}etection:
  {P}atch{C}ore method for {I}ndustrial {A}nomaly {D}etection + {C}{L}{I}{P}.
\newblock
  \href{https://github.com/LuigiFederico/PatchCore-for-Industrial-Anomaly-Detection}{https://github.com/LuigiFederico/PatchCore-for-Industrial-Anomaly-Detection}.

\bibitem[Chen et~al., 2024]{GLASS}
Chen, Q., Luo, H., Lv, C., and Zhang, Z. (2024).
\newblock A unified anomaly synthesis strategy with gradient ascent for
  industrial anomaly detection and localization.

\bibitem[Defard et~al., 2020]{PaDiM}
Defard, T., Setkov, A., Loesch, A., and Audigier, R. (2020).
\newblock Padim: a patch distribution modeling framework for anomaly detection
  and localization.
\newblock {\em CoRR}, abs/2011.08785.

\bibitem[digilab.co, 2023]{Curse_dimensionnality}
digilab.co, P. T.~D. (2023).
\newblock What is the curse of dimensionality in machine learning?
\newblock
  \href{https://www.digilab.co.uk/posts/the-curse-of-dimensionality-in-machine-learning}{link}.

\bibitem[Douze et~al., 2024]{Faiss}
Douze, M., Guzhva, A., Deng, C., Johnson, J., Szilvasy, G., Mazar{\'e}, P.-E.,
  Lomeli, M., Hosseini, L., and J{\'e}gou, H. (2024).
\newblock The faiss library.(2024).
\newblock {\em arXiv preprint arXiv:2401.08281}.

\bibitem[Hanley and McNeil, 1982]{AUROC}
Hanley, J.~A. and McNeil, B.~J. (1982).
\newblock The meaning and use of the area under a receiver operating
  characteristic (roc) curve.
\newblock {\em Radiology}, 143(1):29--36.

\bibitem[Hu et~al., 2024]{DMAD}
Hu, J., Chen, X., Gan, Z., Peng, J., Zhang, S., Zhang, J., Wang, Y., Wang, C.,
  Cao, L., and Ji, R. (2024).
\newblock Dmad: Dual memory bank for real-world anomaly detection.

\bibitem[Ishida et~al., 2023]{10007829}
Ishida, K., Takena, Y., Nota, Y., Mochizuki, R., Matsumura, I., and Ohashi, G.
  (2023).
\newblock {SA-PatchCore: Anomaly Detection in Dataset With Co-Occurrence
  Relationships Using Self-Attention}.
\newblock {\em IEEE Access}, pages 3232--3240.

\bibitem[Jiang et~al., 2024]{s24051368}
Jiang, Z., Zhang, Y., Wang, Y., Li, J., and Gao, X. (2024).
\newblock Fr-patchcore: An industrial anomaly detection method for improving
  generalization.
\newblock {\em Sensors}, 24(5).

\bibitem[Jolliffe, 2002]{PCA}
Jolliffe, I.~T. (2002).
\newblock {\em Principal Component Analysis}.
\newblock Springer New York, New York, NY.

\bibitem[Kim and Chung, 2023]{Kim_Chung_2023}
Kim, G.-I. and Chung, K. (2023).
\newblock Patchcore-based anomaly detection using major object segmentation.
\newblock {\em International Journal on Advanced Science, Engineering and
  Information Technology}, 13(4):1480–1485.

\bibitem[Kruse and Rosenhahn, 2025]{multiflows}
Kruse, M. and Rosenhahn, B. (2025).
\newblock Multi-flow: Multi-view-enriched normalizing flows for industrial
  anomaly detection.

\bibitem[Lee et~al., 2022]{CFA}
Lee, S., Lee, S., and Song, B.~C. (2022).
\newblock Cfa: Coupled-hypersphere-based feature adaptation for target-oriented
  anomaly localization.

\bibitem[Lee and Kang, 2022]{AnoViT}
Lee, Y. and Kang, P. (2022).
\newblock Anovit: Unsupervised anomaly detection and localization with vision
  transformer-based encoder-decoder.

\bibitem[Li et~al., 2025]{Distillation}
Li, J., Li, M., Huang, S., Wang, G., and Zhao, X. (2025).
\newblock Industrial image anomaly detection via synthetic-anomaly contrastive
  distillation.
\newblock {\em Sensors}, 25(12).

\bibitem[Liu et~al., 2024]{Survey_anomaly_1}
Liu, J., Xie, G., Wang, J., Li, S., Wang, C., Zheng, F., and Jin, Y. (2024).
\newblock Deep industrial image anomaly detection: A survey.
\newblock {\em Machine Intelligence Research}, 21(1):104–135.

\bibitem[Liu et~al., 2021]{UTAD}
Liu, Y., Zhuang, C., and Lu, F. (2021).
\newblock Unsupervised two-stage anomaly detection.

\bibitem[McInnes et~al., 2020]{UMAP}
McInnes, L., Healy, J., and Melville, J. (2020).
\newblock Umap: Uniform manifold approximation and projection for dimension
  reduction.

\bibitem[Montero, 2024]{Survey_anomaly_2}
Montero, M. (2024).
\newblock A journey into image anomaly detection with deep learning.
\newblock
  \href{https://www.ridgerun.ai/post/a-journey-into-image-anomaly-detection-with-deep-learning}{link}.

\bibitem[Roth et~al., 2022]{Patchcore}
Roth, K., Pemula, L., Zepeda, J., Schölkopf, B., Brox, T., and Gehler, P.
  (2022).
\newblock Towards total recall in industrial anomaly detection.

\bibitem[Saberi-Movahed et~al., 2024]{NMF}
Saberi-Movahed, F., Berahman, K., Sheikhpour, R., Li, Y., and Pan, S. (2024).
\newblock Nonnegative matrix factorization in dimensionality reduction: A
  survey.

\bibitem[Salehi et~al., 2020]{MKD}
Salehi, M., Sadjadi, N., Baselizadeh, S., Rohban, M.~H., and Rabiee, H.~R.
  (2020).
\newblock Multiresolution knowledge distillation for anomaly detection.

\bibitem[Santos et~al., 2023]{2307.10792}
Santos, J., Tran, T., and Rippel, O. (2023).
\newblock Optimizing patchcore for few/many-shot anomaly detection.

\bibitem[Song et~al., 2021]{AnoSeg}
Song, J., Kong, K., Park, Y.-I., Kim, S.-G., and Kang, S.-J. (2021).
\newblock Anoseg: Anomaly segmentation network using self-supervised learning.

\bibitem[Srivignesh, 2021]{AE}
Srivignesh (2021).
\newblock Dimensionality reduction using autoencoders in python.
\newblock
  \href{https://www.analyticsvidhya.com/blog/2021/06/dimensionality-reduction-using-autoencoders-in-python/}{link}.

\bibitem[Wyatt et~al., 2022]{AnoDDPM}
Wyatt, J., Leach, A., Schmon, S.~M., and Willcocks, C.~G. (2022).
\newblock Anoddpm: Anomaly detection with denoising diffusion probabilistic
  models using simplex noise.
\newblock In {\em 2022 IEEE/CVF Conference on Computer Vision and Pattern
  Recognition Workshops (CVPRW)}, pages 649--655.

\bibitem[Xie et~al., 2024]{SurveyIAD}
Xie, G., Wang, J., Liu, J., Lyu, J., Liu, Y., Wang, C., Zheng, F., and Jin, Y.
  (2024).
\newblock Im-iad: Industrial image anomaly detection benchmark in
  manufacturing.

\bibitem[Yang et~al., 2022]{MemSeg}
Yang, M., Wu, P., Liu, J., and Feng, H. (2022).
\newblock Memseg: A semi-supervised method for image surface defect detection
  using differences and commonalities.

\bibitem[Yao et~al., 2024]{GLAD}
Yao, H., Liu, M., Wang, H., Yin, Z., Yan, Z., Hong, X., and Zuo, W. (2024).
\newblock Glad: Towards better reconstruction with global and local adaptive
  diffusion models for unsupervised anomaly detection.

\bibitem[Yi and Yoon, 2020]{PatchSVDD}
Yi, J. and Yoon, S. (2020).
\newblock Patch svdd: Patch-level svdd for anomaly detection and segmentation.

\bibitem[Yu et~al., 2021]{FastFlow}
Yu, J., Zheng, Y., Wang, X., Li, W., Wu, Y., Zhao, R., and Wu, L. (2021).
\newblock Fastflow: Unsupervised anomaly detection and localization via 2d
  normalizing flows.

\bibitem[Zagoruyko and Komodakis, 2016]{WideResNet}
Zagoruyko, S. and Komodakis, N. (2016).
\newblock Wide residual networks.
\newblock {\em CoRR}, abs/1605.07146.

\bibitem[Zavrtanik et~al., 2021]{DRAEM}
Zavrtanik, V., Kristan, M., and Skočaj, D. (2021).
\newblock Draem -- a discriminatively trained reconstruction embedding for
  surface anomaly detection.

\bibitem[Zhang et~al., 2021]{PEDENet}
Zhang, K., Wang, B., and Kuo, C. C.~J. (2021).
\newblock Pedenet: Image anomaly localization via patch embedding and density
  estimation.

\bibitem[Zou et~al., 2022]{ViSA}
Zou, Y., Jeong, J., Pemula, L., Zhang, D., and Dabeer, O. (2022).
\newblock Spot-the-difference self-supervised pre-training for anomaly
  detection and segmentation.
\newblock In {\em European Conference on Computer Vision}.

\end{thebibliography}
\end{document}